\documentclass[11pt]{article}

\usepackage[preprint]{acl}

\usepackage{times}
\usepackage{latexsym}

\usepackage[T1]{fontenc}

\usepackage[utf8]{inputenc}

\usepackage{microtype}
\usepackage{inconsolata}
\usepackage{graphicx}
\usepackage{amsmath}
\usepackage{booktabs}
\usepackage{xcolor}
\usepackage{subcaption}
\usepackage{tikz}

\title{What LLM Agreement Can and Cannot Do for Grammatical Error Correction: Corpus Construction and Reference-Based Evaluation}

\author{
Mengyang Qiu\raisebox{-0.1\height}{\includegraphics[height=0.7em]{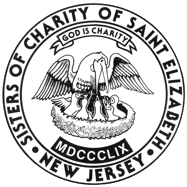}\includegraphics[height=0.7em]{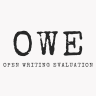}}$^{*}$
\quad Yuchen Li\raisebox{-0.1\height}{\includegraphics[height=0.7em]{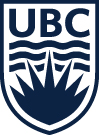}}
\quad Yang Gu\raisebox{-0.1\height}{\includegraphics[height=0.7em]{OWE.png}}
\quad Zihao Huang\raisebox{-0.1\height}{\includegraphics[height=0.7em]{OWE.png}}
\quad
Jungyeul Park\raisebox{-0.1\height}{\includegraphics[height=0.7em]{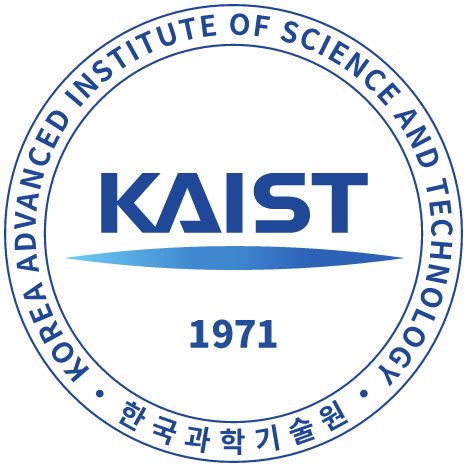}}{\includegraphics[height=0.7em]{OWE.png}}\thanks{Corresponding authors: \texttt{mqiu@steu.edu} (M.~Qiu) and \texttt{jungyeul@kaist.ac.kr} (J.~Park).} \\
\raisebox{-0.1\height}{\includegraphics[height=0.9em]{SEU.png}} Saint Elizabeth University, Morristown, NJ, United States\\
\raisebox{-0.1\height}{\includegraphics[height=0.9em]{ubc.png}} The University of British Columbia, Vancouver, Canada\\
\raisebox{-0.1\height}{\includegraphics[height=0.9em]{OWE.png}} Open Writing Evaluation, Côtes-d'Armor, France\\
\raisebox{-0.1\height}{\includegraphics[height=0.9em]{KAIST}} Korea Advanced Institute of Science \& Technology, Daejeon, South Korea\\
}

\begin{document}
\maketitle

\begin{abstract}
Multiple large language models (LLMs) can now correct the same learner text at little cost. When they agree, how useful is that agreement for building grammatical error correction corpora and the references used to evaluate systems? We argue that agreement should be recorded as evidence, not used as a verdict. Each edit is stored with the models that proposed it. Edits that most models share form the correction target, and edits they dispute stay open. We examine this framework at the two ends of reference availability, with Chinese learner sentences that have about ten human corrections each (YACLC) and French texts by Swedish schoolchildren that have none (WIF). Agreement carries real information. The more models propose an edit, the more annotators make it, and a model agrees with an annotator about as well as another annotator does. Without references, agreed edits correct over 90\% of documented learner forms, and the corrections chosen by agreement clear 87\% of the problems flagged by a rule-based checker. Agreement also has a clear limit. Models agree with each other far more than annotators do, they rarely propose the less common corrections that annotators make, and model-written references favor model corrections, even when a different model wrote them. LLM agreement can build and document correction targets, but human references remain necessary for the range of valid corrections.\footnote{Code and prompts are available at \url{https://github.com/open-writing-evaluation/gec-agreement}.}
\end{abstract}

\section{Introduction}
\label{sec:introduction}

Grammatical error correction (GEC) systems are trained and evaluated on learner texts paired with corrected versions, called references. Writing references is costly, and one reference rarely covers all valid corrections. Annotators correct the same sentence in different ways, so a system that chooses another acceptable correction is counted as wrong \citep{bryant-ng-2015-far,choshen-abend-2018-inherent}. Corpora with several references per sentence reduce this problem \citep{napoles-etal-2017-jfleg,wang-etal-2021-yaclc-chinese,zhang-etal-2022-mucgec}, but they are expensive to build and exist for few languages and learner groups. Large language models (LLMs) now lower the cost of corrections, and the outputs of several models can be compared.

Agreement among these outputs is an attractive signal. Combining outputs from several correction systems improves benchmark scores \citep{qorib-etal-2022-frustratingly,raina-gales-2023-minimum}, and voting over several outputs of one LLM reduces over-correction \citep{goto-etal-2026-edit}. These methods reach a verdict by selecting or combining corrections into one output. LLM-written references have also been proposed as a remedy for the limited coverage of human references \citep{rozovskaya-roth-2026-toward,zhan-etal-2026-jelv}.

A verdict suits the goal of producing one better output, but for corpora and references, what is discarded can matter. Human corrections vary for good reasons, because annotators read a learner's intent differently and prefer different repairs \citep{aroyo-welty-2015-truth,plank-2022-problem}. LLM outputs, in contrast, tend to converge on a narrow set of likely answers \citep{padmakumar-he-2024-writing,wu-etal-2025-generative}. If corpora and references are built from LLM agreement, they may inherit this narrowness, and evaluation against them may favor corrections that look like LLM output. However, model agreement and human agreement in GEC have not been systematically compared on the same sentences, so it is unclear what agreement can support and where it stops.

This paper argues that agreement should be recorded as evidence, not used as a verdict. We propose a simple framework for doing so. Each model's correction is broken into edits, and each edit is stored with the models that proposed it. Edits are labeled only by their operation (something is missing, replaced, unnecessary or in the wrong order), so the same records work in any language. Edits that most models share form the correction target, and places where the models disagree stay open for a human reader. Nothing is discarded, so the resulting corpus shows how much support lies behind each correction.

We then test what this evidence can and cannot do at the two ends of reference availability, with the same five LLMs. YACLC provides Chinese learner sentences with about ten human corrections each \citep{wang-etal-2021-yaclc-chinese}, so model agreement can be compared directly with human agreement. WIF provides French texts written by Swedish schoolchildren with no corrections at all \citep{lindqvist-2026-written}, where agreement would be most useful.

The two cases tell a consistent story. Agreement can build and document correction targets, even where no reference exists. It cannot replace human references. Models agree with each other far more than people do, they rarely make the less common corrections that people make, and references written by models favor model corrections.

\section{Related work}
\label{sec:related}

\paragraph{Combining corrections}
\citet{qorib-etal-2022-frustratingly} learn which edits to keep when combining GEC systems. \citet{raina-gales-2023-minimum} use minimum Bayes risk decoding to select or combine corrections. \citet{goto-etal-2026-edit} vote on edits across several outputs of a single LLM and find that voting reduces over-correction in seven languages. These methods aim to produce one better output. We use agreement differently, as evidence to be recorded. Every edit is kept with the models that proposed it, so that disagreement stays visible.

\paragraph{References and evaluation}
GEC systems are usually evaluated against human references, with edit-based scores such as MaxMatch \citep{dahlmeier-ng-2012-better} and ERRANT \citep{bryant-etal-2017-automatic}. A known problem is that these scores undercount valid corrections, and more references raise the scores of systems and humans alike \citep{bryant-ng-2015-far,choshen-abend-2018-inherent}. Corpora with many references address this directly \citep{wang-etal-2021-yaclc-chinese,zhang-etal-2022-mucgec}. Chunk-based metrics make scoring against several references less sensitive to how the changes are split into edits \citep{ye-etal-2023-cleme,ye-etal-2025-cleme2}. \citet{rozovskaya-roth-2026-toward} have an LLM write, for each system output, the closest correct reference, and find that human references underestimate LLM-based systems. \citet{zhan-etal-2026-jelv} use a classifier trained on LLM judgments to accept valid system edits that the references miss. Reference-less GEC metrics score an output without any reference, using its grammaticality, fluency and meaning preservation \citep{napoles-etal-2016-theres,asano-mizumoto-inui:2017:IJCNLP,yoshimura-etal-2020-reference}, LLM judgments \citep{kobayashi-etal-2024-large}, or LLM post-editing \citep{ostling-etal-2025-llm}. Panels of LLM judges have also been studied beyond GEC \citep{verga-etal-2024-replacing}. In the LLM-based approaches, models write references or judge outputs, and so help decide what counts as correct. We keep human corrections as the standard and measure how far model corrections cover them, and the reverse.

\paragraph{Human and model variation}
Annotation research treats disagreement as information rather than noise \citep{aroyo-welty-2015-truth,uma-etal-2021-learning,plank-2022-problem}. LLMs, by contrast, tend to produce less varied output than people \citep{padmakumar-he-2024-writing,wu-etal-2025-generative}. In second-language writing, three LLMs produced similar results on lexical and syntactic measures when proofreading essays \citep{sung-etal-2025-comparing}. We apply this view to model outputs. Disagreement among models is recorded as information, and model and human variation are compared on the same sentences and scale.

\section{Framework: agreement as recorded evidence}
\label{sec:framework}

The framework is stated for \emph{minimal corrections}, which fix grammatical, lexical, spelling and punctuation errors while keeping the learner's words and sentence structure wherever possible. \emph{Fluency corrections}, which may also change words and structure so that the text sounds natural, define a different task, since a minimal and a fluency correction of the same sentence can both be appropriate and still share few edits. Appendix~\ref{app:fluency} describes how the framework treats them.

\subsection{Edit records}
Existing annotation frameworks combine edit extraction with error classification. ERRANT extracts and classifies edits for English \citep{bryant-etal-2017-automatic}, and Chinese, Korean and multilingual frameworks add categories for language-specific phenomena \citep{gu-etal-2025-improving,yoon-etal-2023-towards,qiu-etal-2025-multilingual}. These categories help analyze the kinds of errors, but building corpora and comparing corrections do not require them. We therefore give M2 a restricted role. It records the changes needed to turn a source into a correction, for reconstruction and scoring \citep{dahlmeier-ng-2012-better}. Categories can be added later as an optional layer.

Each correction is compared with its source and broken into edits. An edit has a source position, an operation and a replacement. Four operations cover every change. \textsc{M} (missing) inserts material, \textsc{R} (replacement) replaces it, \textsc{U} (unnecessary) deletes it, and \textsc{W} (word order) puts the same material in a new order. The labels keep their usual meanings, but they describe a change relative to the given correction, not a diagnosis of the learner's error. A word or phrase that moves across unchanged material can be recorded as a linked \textsc{U} and \textsc{M} with the same material and counted as one \textsc{W}, rather than as one large replacement or two unrelated edits. Appendix~\ref{app:records} shows how such a link is stored.

Three requirements make the records reliable. Applying the edits to the source must rebuild the correction exactly. Positions refer to the original source, counted in a unit fixed for each language, such as characters for languages written without spaces between words and words for others. The rules for extracting and grouping edits must be fixed and applied in the same way to model outputs and human references \citep{felice-etal-2016-automatic}. A simple label set does not mean as few records as possible. One replacement covering a whole sentence would rebuild the correction but hide which parts changed.

The \emph{support} of an edit is the number of models that propose it:
\[
s_i(e)=\sum_{m=1}^{M}\mathbf{1}\left[e\in E_i^{(m)}\right],
\]
where $E_i^{(m)}$ is the set of edits that model $m$ makes in sentence $i$. Each model contributes at most one vote per edit. Support depends on the panel, that is, the set of models, and on the instructions. It is not a probability that an edit is correct.

\subsection{Measuring agreement}
\label{sec:measuring}
Agreement between two sets of corrections is measured by \emph{pairwise edit $F_1$}, the number of edits that two corrections share divided by the average number of edits they make. Pooled over sentences,
\[
F_1(j,k)=\frac{2\sum_i |E_i^{(j)}\cap E_i^{(k)}|}{\sum_i |E_i^{(j)}|+\sum_i |E_i^{(k)}|},
\]
where $E_i^{(j)}$ is the set of edits in correction $j$ for sentence $i$. Agreement ranges from 0, when no edit is shared, to 1, when the edits are identical. It is symmetric, so neither correction is treated as the reference. Sentences that neither correction changes contribute nothing. Two edits match \emph{exactly} if they change the same span in the same way, and match by \emph{location} if they change the same span in any way. The location view separates disagreement about where to correct from disagreement about how. The same measure applies to two models, two annotators, or a model and an annotator.

\subsection{From records to targets}
\label{sec:targets}
Support sorts the edits of a text into three groups. \emph{Agreed edits} are proposed by more than half of the models. A \emph{contested spot} is a source span that more than half of the models change, but where no single replacement has that much support. All other edits are \emph{minority edits}. They are kept in the records as alternatives rather than discarded.

A minimal target can be formed in two ways. \emph{Edit voting} applies all agreed edits to the source. Because any two agreed edits share at least one model, and one model's edits never overlap, two agreed edits never overlap either and can always be applied together. Contested spots stay unchanged and marked, since their alternatives may depend on each other and cannot be combined freely, so a voted target can remain incomplete or ungrammatical there (Table~\ref{tab:example}). \emph{Candidate selection} keeps one model's whole correction. Each candidate is treated as a system output and scored against a single reference made of the edits that most of the other models make,
\[
C_i^{-m}=\Big\{e:\sum_{j\neq m}\mathbf{1}\big[e\in E_i^{(j)}\big]\geq k\Big\},
\]
where $k$ is more than half of the other $M-1$ models. The candidate with the highest edit $F_1$ against this majority reference is kept, a rule close to minimum Bayes risk selection \citep{raina-gales-2023-minimum}. Leaving the candidate's own model out of the reference prevents it from voting for itself. If no candidate shares any edit with its majority reference, selection abstains and the sentence is left for review. Ties go to the candidate with fewer edits. Voting gives the edits with the strongest support, while selection gives a correction that one model wrote as a whole.

Models are not independent voters. They share training data, preferred formulations and systematic errors, so their agreement may reflect a sound repair, a shared preference or a shared mistake. The majority reference removes a candidate's own vote but not these dependencies. Results should therefore be checked against changes to the panel and against repeated runs of the same models.

\section{Case studies: setup}
\label{sec:setup}

\paragraph{Models}
The panel has five models from three regions. GPT-6.1 Sol and Claude Sonnet 5.5 come from the United States, Qwen3.8 and DeepSeek-V4-Pro from China, and Mistral Medium 3.5 from Europe. The same panel corrected both corpora. All models ran with their provider's default settings, except reasoning, which was set to each model's lowest supported level (Appendix~\ref{app:models}). Default reasoning levels range from none to the highest available, so the lowest level is the closest common setting. With five models, an edit is agreed when at least three models propose it.

\paragraph{Prompts and answers}
Each request asked for one correction, minimal or fluency, with instructions in English and the answer as a small JSON object (Appendix~\ref{app:prompts}). A pilot on 20 development sentences and 10 French texts checked the answer format and the settings, and the prompts were not adjusted for scores or agreement. Models saw neither the YACLC references nor each other's outputs. Of the 11,040 replies, 11,039 contained a usable correction. Answers were read with fixed rules applied to all models (Appendix~\ref{app:parsing}).

\paragraph{YACLC}
We used the validation set of YACLC, which has 1,000 sentences \citep{wang-etal-2021-yaclc-chinese}. Each sentence was corrected by 9 to 11 of the corpus's 183 annotators, who wrote a minimal correction and, in some cases, a fluency correction. The data do not identify who wrote which correction. We split the set by essay into 100 development sentences, used only for the pilot, and 900 reported sentences. All results come from the 900. Comparisons with annotators use the 898 sentences that have at least five minimal corrections (Appendix~\ref{app:data}).

\paragraph{WIF}
The Written Production in Learner French corpus\footnote{\url{https://doi.org/10.23695/kswj-db84}} contains 104 picture-story retellings written by Swedish pupils in grades 6 to 9, aged 11 to 15, who learn French after English \citep{lindqvist-2026-written,lindqvist-2024-wif-data}. The texts total 8,827 words and have no corrections. Models corrected each text as a whole. Swedish or English words in the texts were to be replaced by the French word they stand for, and marks for illegible words were kept.

\paragraph{Edits and evaluation}
All comparisons are based on edits, extracted with jp-errant \citep{wang-etal-2025-refined}, using the language-independent tier of its multilingual version \citep{qiu-etal-2025-multilingual}. The unit is the character for Chinese, as is the default in recent Chinese GEC evaluation practice \citep[e.g.,][]{zhang-etal-2022-mucgec}, and the word for French, as tokenized by Stanza \citep{qi-etal-2020-stanza}. When a correction moves material across unchanged text, jp-errant records a deletion and an insertion of the same material. We link the two and count them as one \textsc{W} edit (Appendix~\ref{app:records}). All 23,197 source--correction pairs rebuild exactly from their edits. Agreement between two corrections is pairwise edit $F_1$ (Section~\ref{sec:measuring}). Scores against references are $F_{0.5}$, which weights precision more than recall. As in ERRANT and ChERRANT \citep{bryant-etal-2017-automatic,zhang-etal-2022-mucgec}, the scored correction is split into edits like the references, and an edit counts only if the best-matching reference has the same span and correction. Confidence intervals are 95\% bootstrap intervals over sentences or texts. Appendix~\ref{app:checks} repeats the YACLC analyses with movements left unlinked, with words instead of characters, with chunks of merged edits as in CLEME \citep{ye-etal-2023-cleme}, and with MaxMatch scoring \citep{dahlmeier-ng-2012-better}. All show the same pattern.

\section{Case study 1: YACLC, many references}
\label{sec:yaclc}

With about ten annotators per sentence, YACLC lets us compare model agreement with human corrections from two sides. We ask whether the models point to the corrections that people make (Sections~\ref{sec:y-support} and~\ref{sec:y-targets}), and whether they cover the range of corrections that people make (Sections~\ref{sec:y-agreement} and~\ref{sec:y-pools}).

\subsection{Model support tracks human support}
\label{sec:y-support}

\begin{figure}[t]
\centering
\includegraphics[width=0.85\columnwidth]{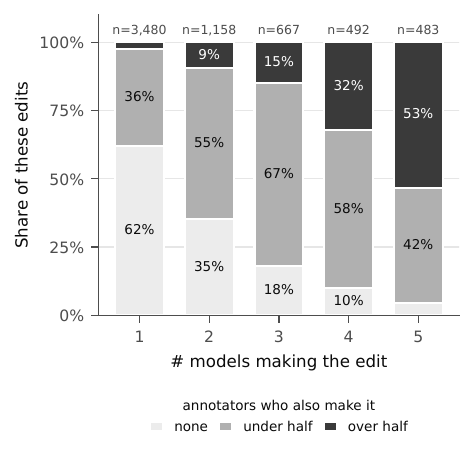}
\caption{Model support and human support for minimal edits in YACLC (898 sentences). Edits proposed by 1 to 5 models are split by the share of annotators who make the same edit (none, under half, or over half), and $n$ is the number of edits in each bar.}
\label{fig:support}
\end{figure}

Figure~\ref{fig:support} groups the minimal edits proposed by the models by their support and shows their human support, the share of annotators who make the same edit. Of the edits proposed by a single model, 62\% are made by no annotator and 3\% by more than half of the annotators. Each additional model shifts this balance. Of the edits proposed by all five models, 5\% are made by no annotator and 53\% by more than half. The reverse view gives the same picture. Of the edits that more than 80\% of annotators make, 77\% are proposed by at least three models and 6\% by none.

The two groups differ in size, however. The 483 edits proposed by all five models cover a small part of what annotators do. Of the 10,866 edits that at most 20\% of annotators make, 85\% are proposed by no model.

Models and annotators also find the same sentences hard. Per sentence, disagreement among annotators correlates with disagreement among models (Spearman $\rho=0.42$, 95\% CI [0.36, 0.47]), also when sentence length is controlled for.

\subsection{Building targets from agreement}
\label{sec:y-targets}

\begin{table}[t]
\centering
\small
\begin{tabular}{@{}lcccc@{}}
\toprule
 & Kept & P & R & $F_{0.5}$ \\
\midrule
GPT-6.1 Sol & 1.00 & .594 & .655 & .606 \\
Claude Sonnet 5.5 & 1.00 & .560 & .631 & .573 \\
Qwen3.8 & 1.00 & .656 & .604 & .645 \\
DeepSeek-V4-Pro & 1.00 & .690 & .599 & .670 \\
Mistral Medium 3.5 & 1.00 & .564 & .572 & .566 \\
\midrule
Candidate selection & 0.71 & .775 & .547 & .715 \\
Edit voting & 1.00 & .801 & .587 & .747 \\
\bottomrule
\end{tabular}
\caption{Minimal corrections in YACLC, scored on all 900 sentences against all the annotators' corrections. Kept is the share of sentences that receive a target. Where selection abstains, the source is scored unchanged.}
\label{tab:targets}
\end{table}

Table~\ref{tab:targets} scores the targets as a GEC benchmark would. Each row is treated as a system output and compared with all the annotators' corrections of the sentence as references, and the scorer uses the best-matching reference for each sentence. For candidate selection, the majority reference of each model contains the edits that at least three of the other four models make. Selection keeps a correction for 71\% of the sentences and abstains on the rest. Its precision is 0.78, against 0.56 to 0.69 for single models, while recall falls. Edit voting reaches the highest $F_{0.5}$ (0.747) without abstaining, because it keeps only the edits that most models share. On the sentences selection keeps, the selected corrections score 0.739, against 0.706 for the best single model on the same sentences. These sentences are somewhat easier than the rest, since one annotator per sentence, scored against the other annotators, also scores higher on them than on all sentences (0.587 against 0.570, Appendix~\ref{app:heldout}).

\subsection{Models agree more with each other than annotators do}
\label{sec:y-agreement}

\begin{table}[t]
\centering
\small
\setlength{\tabcolsep}{4pt}
\begin{tabular}{@{}lcc@{}}
\toprule
 & Exact & Location \\
\midrule
Model--model & .449 [.435, .464] & .548 [.536, .562] \\
Annotator--annotator & .256 [.246, .266] & .394 [.384, .404] \\
Annotator--model & .269 [.259, .279] & .393 [.382, .404] \\
\bottomrule
\end{tabular}
\caption{Pairwise edit $F_1$ for minimal corrections in YACLC (898 sentences), with 95\% confidence intervals. Exact counts the same span changed in the same way, and location the same span changed in any way. Annotator comparisons use five annotators drawn at random (20 draws).}
\label{tab:agreement}
\end{table}

Table~\ref{tab:agreement} compares agreement on the same scale, with five annotators drawn at random for each sentence, as many as there are models. For minimal corrections, agreement is 0.45 between two models and 0.26 between two annotators. Agreement between an annotator and a model is 0.27, so a model agrees with an annotator about as well as another annotator does. The models are not simply more conservative, since they make 2.2 to 3.3 edits per sentence and annotators make 2.8. The pattern stays the same when only the location of edits counts, and with other ways of splitting corrections into edits (Appendix~\ref{app:checks}). The same gap between models and annotators appears for fluency corrections (Appendix~\ref{app:fluency}). A model agrees even more with its own second run, at 0.77 on 300 sentences corrected twice (Appendix~\ref{app:repeats}).

The difference also shows in how widely each edit is shared. Of the 13,818 distinct edits that annotators make, 67\% come from a single annotator. In groups of five, annotators make more edits that only one of the five makes than the models do (6,182 against 3,480), and fewer edits that all five make (155 against 483, Appendix~\ref{app:spread}).

\subsection{Model references cover less}
\label{sec:y-pools}

\begin{figure}[t]
\centering
\includegraphics[width=0.85\columnwidth]{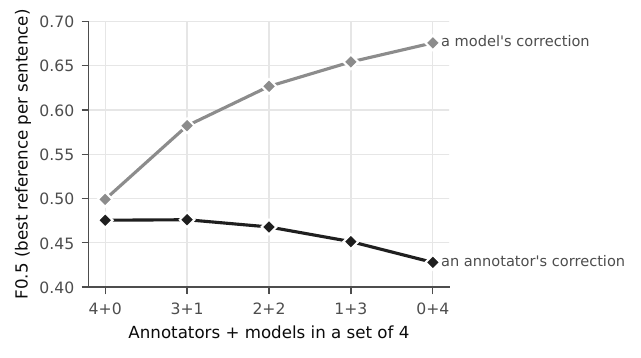}
\caption{An annotator's or a model's correction scored as a system output against sets of four references, from four annotators (left) to four models (right). $F_{0.5}$ uses the best-matching reference per sentence, for minimal corrections in 898 sentences. Annotators are drawn at random (mean of 10 draws), and the model line averages over models and over combinations of the other models.}
\label{fig:pools}
\end{figure}

The narrowness of model corrections matters most when they serve as references. Figure~\ref{fig:pools} treats one correction, an annotator's or a model's, as a system output and scores it against a set of four references, as a GEC benchmark would, with the best-matching reference for each sentence. The set starts with four annotators, and model references then replace them one at a time.

With four human references, a model's correction scores slightly higher than an annotator's (0.50 against 0.48). Model corrections sit near the center of what annotators do, so they often match one of the references, while an individual annotator's correction is more often an uncommon but valid choice. Replacing human references with model references changes the comparison. For an annotator's correction, replacing one of the four changes nothing (0.476 against 0.475), and each further replacement lowers the score, down to 0.43 with four model references. For a model's correction, the score rises from the first replacement on, to 0.58 with one model reference and to 0.68 with four. The model being scored never has its own correction among the references, so the gain comes from other models' corrections. The gap thus grows from 0.02 to 0.11 with one model reference, and to 0.25 with four.

The results hold when any one of the five models is left out (Appendix~\ref{app:checks}). Agreement among models stays between 0.44 and 0.47, and edit support still tracks human support.

Taken together, the models converge on the common corrections. Their majority is a reliable target, but model references cover less of the range of valid corrections than human references do.

\section{Case study 2: WIF, no references}
\label{sec:wif}

WIF is the situation agreement is meant for, since no references exist. YACLC tells us how to read the results. Agreed edits are reliable for common corrections, and what agreement leaves out lies in contested spots and minority edits.

\subsection{Targets and contested spots}

\begin{table}[t]
\centering
\footnotesize
\setlength{\tabcolsep}{4pt}
\begin{tabular}{@{}lccccc@{}}
\toprule
Grade & 6 & 7 & 8 & 9 & All \\
\midrule
Texts & 17 & 26 & 34 & 27 & 104 \\
Words per text & 29 & 71 & 102 & 112 & 85 \\
\multicolumn{6}{@{}l}{Per 100 words} \\
\quad Agreed edits & 37.0 & 24.3 & 27.2 & 27.0 & 27.0 \\
\quad Contested spots & 3.2 & 1.3 & 1.2 & 2.0 & 1.6 \\
Model agreement ($F_1$) & .71 & .79 & .77 & .77 & .77 \\
\midrule
\multicolumn{6}{@{}l}{LanguageTool flags per 100 words} \\
\quad Source & 29.4 & 17.7 & 19.5 & 17.8 & 19.1 \\
\quad Selected target & 2.0 & 4.8 & 3.1 & 2.3 & 3.1 \\
\bottomrule
\end{tabular}
\caption{Minimal correction targets for WIF by grade. Model agreement is pairwise edit $F_1$ among the five models. LanguageTool flags exclude typographic, spacing and style rules.}
\label{tab:wif}
\end{table}

\begin{table}[t]
\centering
\footnotesize
\begin{tabular}{@{}l@{\hspace{6pt}}l@{}}
\toprule
Source & \emph{La nurriture sa pas borta ?} \\
 & (grade 7, \emph{borta} is Swedish for `gone') \\
\midrule
GPT, Claude & \emph{La nourriture n'a pas disparu ?} \\
Qwen & \emph{La nourriture n'est pas partie ?} \\
DeepSeek & \emph{La nourriture, ça ne part pas ?} \\
Mistral & \emph{La nourriture n'est pas [?] ?} \\
\midrule
\multicolumn{2}{@{}l@{}}{Agreed edits} \\
\multicolumn{2}{@{}l@{}}{\quad\emph{nurriture} $\rightarrow$ \emph{nourriture} (5), add \emph{n'} (4)} \\
\multicolumn{2}{@{}l@{}}{Contested spots} \\
\multicolumn{2}{@{}l@{}}{\quad\emph{sa} $\rightarrow$ \emph{a} (2), \emph{est} (2), \emph{, ça ne part} (1)} \\
\multicolumn{2}{@{}l@{}}{\quad\emph{borta} $\rightarrow$ \emph{disparu} (2), \emph{partie} (1), deleted (1), [?] (1)} \\
\bottomrule
\end{tabular}
\caption{One WIF sentence, with the corrections of the five models, the agreed edits and the contested spots (number of models in brackets). Appendix~\ref{app:explanations} gives an explanation generated from the records.}
\label{tab:example}
\end{table}

In WIF, the five models agree much more than in YACLC. Agreement between two models is 0.77 for minimal corrections (Table~\ref{tab:wif}), against 0.45 in Chinese. The two languages use different units (words and characters), so the levels are not directly comparable. Still, most French edits replace a misspelled or wrongly formed word (88\% of edits are replacements, Appendix~\ref{app:records}), which leaves less room for alternatives. Of the 3,922 distinct minimal edits, 61\% are agreed, and 27\% come from a single model. Contested spots are rare, 1.6 per 100 words, and often mark places where the pupil's intended meaning is unclear. Candidate selection keeps a whole correction for 103 of 104 texts.

Table~\ref{tab:example} shows an example. The models agree on two edits and disagree at two spots. The pupil wrote the Swedish word \emph{borta} `gone', and the right French verb is unclear. The two contested spots also depend on each other, because \emph{disparu} requires the auxiliary \emph{a} and \emph{partie} requires \emph{est}. Edit voting fills neither spot, and the records keep both coherent alternatives.

Table~\ref{tab:wif} breaks these numbers down by grade. Grade 6 texts are short and contain the most agreed edits per 100 words. Agreement among models is somewhat lower there (0.71 against 0.77 to 0.79), although the difference is not reliable ($-0.06$ for grade 6 minus grades 7--9, 95\% CI [$-0.14$, 0.04]).

\begin{figure}[t]
\centering
\includegraphics[width=0.85\columnwidth]{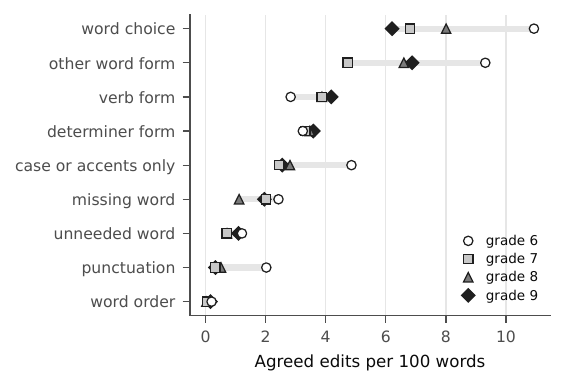}
\caption{Agreed minimal edits per 100 words in WIF, by error type and grade. Types follow simple rules (Appendix~\ref{app:wif}). The grey bar spans the lowest to the highest grade.}
\label{fig:wif-types}
\end{figure}

\subsection{Checks without new annotation}

Without references, the targets can still be checked against what is already known about the corpus. Two checks need no new annotation.

The first uses learner forms that \citet{lindqvist-2026-written} documents in this corpus. These are spelling variants of \emph{mère} `mother' (e.g., \emph{mére}, \emph{mere}, \emph{maire}) and \emph{garçon} `boy' (\emph{garcon}, \emph{garzon}), and adaptations of English \emph{basket} or Swedish \emph{korg} for \emph{panier} `basket'. The agreed edits correct 91\% of the 43 occurrences of the \emph{mère} variants, all 31 \emph{garçon} variants, and 94\% of the 119 \emph{panier} cases. The last result is notable, since \emph{basket} is also a French word. Single models correct 88\% to 98\% of the \emph{mère} variants and 62\% to 100\% of the \emph{panier} cases.

The second check uses the default French rules of LanguageTool 6.8, a rule-based grammar checker that shares nothing with the models.\footnote{\raggedright Run locally through \texttt{language\_tool\_python} 3.4.0, \url{https://pypi.org/project/language_tool_python/}.} Its error counts have been used for reference-less GEC evaluation \citep{napoles-etal-2016-theres}. It flags 19.1 problems per 100 words in the source texts and 3.1 in the selected targets. Of the problems flagged in a source, 87\% no longer appear in its target (Table~\ref{tab:wif}, Appendix~\ref{app:wif}), against 79\% to 91\% for single models.

Grouped into error types by simple rules, the agreed edits also describe the learners (Figure~\ref{fig:wif-types}). Grade 6 texts have the most edits (10.6 more per 100 words than grades 7 to 9, 95\% CI [2.2, 19.6]), mainly in word choice, other word forms, accents and punctuation. Grades 7 to 9 differ little in total, but verb-form edits rise with grade (Spearman $\rho=0.26$, 95\% CI [0.06, 0.46]). Without any reference, the targets can thus document the corpus and support feedback, and the contested spots, which are most frequent in the youngest pupils' texts, show where human review can start.

\section{Discussion}
\label{sec:discussion}

\subsection{What agreement can do}
Across both corpora, agreement among LLMs is informative evidence. In YACLC, support predicts how many annotators make an edit, and model disagreement points to the sentences where annotators disagree too. In WIF, where no reference exists, agreed edits repair documented learner forms, selected corrections clear most problems found by an independent checker, and contested spots mark the places that need a human reader. Recording support turns a set of model outputs into a corpus that states how much evidence lies behind each correction, and the edit records make this possible across languages.

\subsection{What agreement cannot do}
Agreement shows support, not correctness, and support from five models is not the same as the range of valid corrections. Models agree with each other far more than annotators do, and a single model agrees with itself more still. They cover the common corrections well and the less common ones poorly. This mirrors the less varied LLM output reported in other domains \citep{padmakumar-he-2024-writing,wu-etal-2025-generative}.

For reference-based evaluation, the consequence is direct. References written only by models make model corrections look better and human corrections look worse, and the gap grows with the share of model references. Benchmarks built from LLM output would therefore reward systems for resembling LLMs. This qualifies proposals to replace or expand human references with corrections that models write or approve \citep{rozovskaya-roth-2026-toward,zhan-etal-2026-jelv}. Model references are useful for covering the common corrections, but they cannot stand in for the variation that human references provide. Checking each model edit for validity can remove wrong corrections, but it does not restore this variation. Our results suggest a practical rule. References should remain mostly human. Model references can help cover common corrections, but even one of them, written by a different model, raises the scores of model corrections. Each reference should therefore record who or what produced it, and scores should be reported with and without model references.

Reference-less evaluation avoids the coverage problem, since it judges an output without references, but not the problem shown here. An LLM judge is itself a model, so it may share the preferences of the models it evaluates and rate model-like corrections above less common human ones. LLM evaluators favor their own outputs \citep{panickssery-etal-2024-llm}, and reference-less GEC metrics can be gamed by outputs that no person would accept \citep{goto-etal-2025-reliability}. Reference-less metrics are themselves validated against human judgments, so human judgments remain necessary either way.

Selection by agreement also changes which texts a corpus represents. High-support corrections tend to be frequent, local and easy to standardize, while less common constructions and unclear meanings end up contested or unresolved. In YACLC, the sentences that selection keeps are easier than the rest, and in WIF, contested spots are most frequent in the texts of the youngest pupils. A corpus filtered too strictly would underrepresent difficult phenomena for training, and an evaluation set filtered the same way would reward the cautious corrections that models already make. Contested spots and minority edits therefore stay in the records, with how many texts each selection rule leaves out.

\subsection{Beyond targets}
\label{sec:beyond}
Learners may need more than a corrected text, such as which words interact, why the new form is appropriate, and whether another wording is possible. Recent work generates such explanations from extracted edits \citep{song-etal-2024-gee,kaneko-okazaki-2024-controlled}, and benchmarks pair edits with evidence words, error types or explanations \citep{fei-etal-2023-enhancing,ye-etal-2025-excgec}. The edit records can feed such a separate layer, where support shows how settled each change is and contested spots let an explanation offer options instead of one answer. Appendix~\ref{app:explanations} shows one such explanation for the sentence in Table~\ref{tab:example}, with what it gets right and wrong. Explanations still need their own evaluation, by experts for accuracy and by learners for usefulness, since agreement on edits does not validate them. Error categories can likewise be added as a layer, as Figure~\ref{fig:wif-types} illustrates. Recording who or what produced each layer, and in which version, lets each be revised separately.

\section{Conclusion}
\label{sec:conclusion}

LLM agreement is useful evidence for building GEC corpora when it is recorded rather than used as a verdict. Stored as edits with their support, it yields correction targets and marks the places that need a human reader, without references or an error taxonomy. It cannot, however, supply the variation in human corrections. Models agree with each other, and with themselves, far more than people do, and references built only from model outputs favor model-like corrections. Human judgment therefore keeps a central role in what automatic comparison cannot settle, such as what counts as a minimal or a fluency correction, how contested spots are resolved, whether high-agreement edits share an error, and whether explanations are right. Future GEC corpora can use LLM agreement to build and document targets, while keeping human references, and the record of who produced each one, at the center of evaluation.

\section*{Limitations}

All models ran at their lowest reasoning level, the closest common setting across providers. Higher levels also use far more tokens. In the pilot, two models at their default levels used 1,200 to 2,500 reasoning tokens per sentence and often ran out of output space before answering. However, agreement may differ at higher levels. A natural next step is to test whether more reasoning makes models converge further or diverge.

The prompts were the same for all models, so that no model was favored. However, other wordings, or instructions in Chinese or French rather than English, may change the corrections. The panel has five models from three regions. The main results hold when any one model is left out, but a different panel may agree more or less. Closed models also change over time. We record exact identifiers and settings, but later versions may behave differently.

YACLC is one of the few GEC corpora with about ten corrections per sentence, including fluency corrections, so model agreement can be compared directly with human agreement. Only its validation set has public corrections, so the YACLC analyses use the 900 reported sentences of that set. WIF is a recent corpus with no corrections, the situation in which agreement would be most useful. It is small (104 texts), and its targets were not checked by human annotators. The two checks we use cover only documented learner forms and errors that a rule-based checker detects. Future work can have annotators review the WIF targets and apply the framework to other corpora and languages.

\section*{Ethics statement}

The YACLC validation set is publicly available for non-commercial research, and its terms do not allow redistribution. We release only our model corrections, not the corpus or its annotations. The WIF corpus is distributed by Språkbanken Text for research use, with access on request. Its texts were written by schoolchildren and are distributed in anonymized form. We do not redistribute the texts or our corrections of them, which are available on request. No new human data were collected.

\bibliography{references,ref2}

\appendix

\section{Setup details}
\label{app:setup}

This appendix gives the details of the setup in Section~\ref{sec:setup}. It covers the models and their settings, the prompts, how the answers were read, and how the corpora were prepared.

\subsection{Models and settings}
\label{app:models}

\begin{table*}[t]
\centering
\footnotesize
\begin{tabular}{@{}lllp{0.30\textwidth}@{}}
\toprule
Model & Identifier & Access & Reasoning setting \\
\midrule
GPT-6.1 Sol & \texttt{gpt-6.1-sol} & OpenAI & \texttt{reasoning\_effort=low} (lowest available) \\
Claude Sonnet 5.5 & \texttt{claude-sonnet-5-5} & Anthropic & effort \texttt{low}, thinking \texttt{between\_tools} (no thinking without tools) \\
Qwen3.8 & \texttt{Qwen/Qwen3.8-2.4T-A95B} & Together & \texttt{reasoning\_effort=low} (thinking cannot be turned off) \\
DeepSeek-V4-Pro & \texttt{deepseek-ai/DeepSeek-V4-Pro-0813} & Together & thinking off \\
Mistral Medium 3.5 & \texttt{mistral-medium-3-5} & Mistral & \texttt{reasoning\_effort=none} \\
\bottomrule
\end{tabular}
\caption{The model panel. All other settings, including temperature, were left at the provider's defaults. Output limits were set high enough that no reply was cut off.}
\label{tab:models}
\end{table*}

Table~\ref{tab:models} records the exact models and settings, so that the runs can be repeated. We used each model's lowest reasoning level for three reasons. Default levels range from no reasoning to the highest level, so the lowest level is the closest common footing. A named lowest level is easier to reproduce than provider defaults, which change. In the pilot, two models at their default levels used 1,200 to 2,500 reasoning tokens per sentence and often ran out of output space before answering. GPT and Claude corrections of the main runs were requested through the providers' batch interfaces, and all other requests were sent live. Batch and live requests are identical in content.

\subsection{Prompts}
\label{app:prompts}

Each model received a minimal and a fluency prompt for each language, with the learner sentence or text inserted. Each prompt asks for one correction, returned as a small JSON object. The minimal prompts ask the model to fix every error while keeping the learner's words and sentence structure, and to return an acceptable sentence unchanged. The fluency prompts ask for a rewrite that sounds natural to a native speaker. The French prompts also ask the model to replace Swedish or English words with the French word meant, to keep \texttt{[?]} for illegible words, and to keep the line breaks. All prompts, including the one used for the explanations (Appendix~\ref{app:explanations}), are in the accompanying repository.

\subsection{Reading the answers}
\label{app:parsing}

Models do not always answer in the requested format, so answers were read with fixed rules, the same for every model. When a reply contained several answers, the last one counted, since models sometimes revised themselves within a reply. The rules accept three forms of answer. Rule (1) accepts a JSON object with a \texttt{correction} field, including one wrapped in other JSON. Rule (2) accepts the requested JSON with unescaped quotation marks or a missing final brace. Rule (3) accepts an answer after an explicit marker such as ``Final answer:''. The rules repair format only and never look at the correction itself. Rule (2) was needed for 95 of the 11,040 replies, 91 of them from Qwen, and rule (3) was never needed in the final runs. One reply, a Mistral fluency correction, contained no readable answer and was recorded as a generation failure. Rerunning the YACLC analyses with only answers read under rule (1) changes no reported agreement or $F_{0.5}$ value by more than 0.01. In WIF, every answer was read under rule (1).

\subsection{Data processing}
\label{app:data}

The two corpora were prepared as follows before the models saw them, and all texts were normalized in the same way before comparison.

\paragraph{YACLC} The validation set was split by essay with a fixed seed, so that no essay contributes to both the development and the reported sentences. Twenty-four corrections in four sentences contained the annotation tool's edit codes, delimited by an invisible character, instead of a corrected sentence, and were removed.

\paragraph{WIF} The header line of each text was removed. Transcriber marks for illegible words were replaced by \texttt{[?]}, which models were asked to keep, and other transcriber marks were removed.

\paragraph{Normalization} The same steps were applied to all sources, references and model outputs. Unicode NFKC normalization unified full- and half-width forms, quotation marks and apostrophes were made straight, and the ligatures \emph{œ} and \emph{æ} were written as \emph{oe} and \emph{ae}. These differences are typographic, not corrections. Without normalization, one model's replacement of full-width with half-width commas counted as many false edits in the pilot.

\section{Framework details}
\label{app:framework}

This appendix expands on Section~\ref{sec:framework}. It describes how the edit records, including linked movements, are used in the two corpora, and how the framework treats fluency corrections.

\subsection{Edit records}
\label{app:records}

Table~\ref{tab:app-records} counts the four operations in the two corpora, with each linked movement counted once. Chinese corrections use all four, while French corrections are mostly replacements, consistent with the many spelling and word-form errors.

When a correction moves a piece of text past unchanged text, a single \textsc{W} edit would have to cover everything in between. We therefore record the movement as a deletion where the text was and an insertion where it goes, linked to each other (Figure~\ref{fig:linked-movement}). A deletion and an insertion of the same text are linked only if both are in the same sentence and that text is not deleted or inserted elsewhere in the same correction. Both records stay in the file, so the correction can still be rebuilt, but in the agreement analyses they count as one \textsc{W} edit, and two corrections share it only if they move the same text from and to the same places. For $F_{0.5}$, a movement is scored as its deletion and its insertion. Movements are rare. Only 25 of the 1,654 agreed Chinese edits and 1 of the 2,387 agreed French edits are movements, and about half of the Chinese ones move a single character and may pair by chance.

\begin{table}[t]
\centering
\small
\begin{tabular}{@{}lccccc@{}}
\toprule
 & M & R & U & W & Moves \\
\midrule
YACLC, annotators & 37.2 & 37.3 & 20.8 & 4.7 & 500 \\
YACLC, models & 33.5 & 39.9 & 22.2 & 4.3 & 211 \\
WIF, models & 8.4 & 87.7 & 3.5 & 0.4 & 5 \\
\bottomrule
\end{tabular}
\caption{Minimal edits by operation (\% of edits, with each linked movement counted once, as \textsc{W}) and the number of linked movements. The counts come from 9,228 annotator and 4,500 model corrections in YACLC and 520 model corrections in WIF.}
\label{tab:app-records}
\end{table}

\begin{figure}[t]
\centering
\resizebox{\columnwidth}{!}{%
\begin{tikzpicture}[x=1pt,y=1pt,font=\footnotesize]
% The two strips show the same text before and after the movement.
\node[anchor=west,inner sep=0pt] at (0,92) {Source};
\node[anchor=west,inner sep=0pt] at (0,48) {Target};
\draw[fill=black!15,draw=black!75,rounded corners=2pt]
  (36,84) rectangle (62,100);
\node[font=\footnotesize\ttfamily\bfseries] at (49,92) {A B};
\draw[fill=black!4,draw=black!35] (66,84) rectangle (214,100);
\node[text=black!65] at (140,92) {Other text};
\node at (230,92) {$\cdots$};
\node[anchor=south,font=\scriptsize,inner sep=2pt] at (214,101) {16};
\draw[draw=black!55] (214,100) -- (214,104);
\draw[fill=black!4,draw=black!35] (36,40) rectangle (184,56);
\node[text=black!65] at (110,48) {Other text};
\draw[fill=black!15,draw=black!75,rounded corners=2pt]
  (188,40) rectangle (214,56);
\node[font=\footnotesize\ttfamily\bfseries] at (201,48) {A B};
\node at (230,48) {$\cdots$};
% A single movement corresponds to the linked deletion and insertion below.
\draw[->,>=stealth,line width=0.7pt,draw=black!75]
  (49,84) .. controls (49,65) and (201,74) .. (201,57);
\node[font=\footnotesize,inner sep=1pt] at (139,78)
  {One word-order movement};
\end{tikzpicture}%
}
\par\vspace{6pt}
\begin{scriptsize}
\begin{verbatim}
A 0 2|||U|||-NONE-|||REQUIRED|||LINK=w1;TO=16|||0
A 16 16|||M|||A B|||REQUIRED|||LINK=w1;FROM=0:2|||0
\end{verbatim}
\end{scriptsize}
\vspace{-6pt}
\caption{One word-order movement and its two M2 records, a deletion (\textsc{U}) and an insertion (\textsc{M}) linked by a shared identifier (\texttt{w1}). Positions refer to the original source, and other text is abbreviated.}
\label{fig:linked-movement}
\end{figure}

\subsection{Fluency corrections}
\label{app:fluency}

The main text applies the framework to minimal corrections. This subsection describes how the framework treats fluency corrections, which may also change words and structure so that the text sounds natural \citep{sakaguchi-etal-2016-reassessing-goals,napoles-etal-2017-jfleg}, and reports the YACLC results for them.

\paragraph{In the framework}
Fluency corrections define a different task from minimal ones. A minimal and a fluency correction of the same sentence can both be appropriate and still share few edits. Agreement is therefore measured only among corrections of the same kind. Fluency corrections can also differ widely in wording and still all be appropriate, so edit voting suits them poorly. For them, the framework keeps every model's rewrite as an alternative. When a single rewrite is needed, the one most similar to the others is selected, using a sentence-level overlap score such as GLEU, an $n$-gram measure for GEC \citep{napoles-etal-2016-gleu-without}. In WIF, the models' fluency rewrites were used only as optional suggestions in the generated explanation (Appendix~\ref{app:explanations}).

\begin{table}[t]
\centering
\small
\setlength{\tabcolsep}{3pt}
\begin{tabular}{@{}lccc@{}}
\toprule
 & M--M & A--A & A--M \\
\midrule
Fluency, exact & .387 & .207 & .193 \\
 & {\footnotesize[.369, .406]} & {\footnotesize[.186, .227]} & {\footnotesize[.181, .205]} \\[3pt]
Fluency, location & .528 & .362 & .337 \\
 & {\footnotesize[.510, .545]} & {\footnotesize[.338, .386]} & {\footnotesize[.322, .353]} \\[3pt]
Minimal, exact & .440 & .242 & .255 \\
 & {\footnotesize[.419, .461]} & {\footnotesize[.228, .255]} & {\footnotesize[.241, .269]} \\
\bottomrule
\end{tabular}
\caption{Pairwise edit $F_1$ for fluency and minimal corrections in YACLC on the same 439 sentences with at least two fluency corrections. M--M compares two models, A--A two annotators, and A--M an annotator and a model. The 95\% confidence intervals appear below the estimates. Annotator comparisons use two annotators drawn at random for fluency and five for minimal corrections (20 draws).}
\label{tab:app-agreement}
\end{table}

\paragraph{Agreement in YACLC}
YACLC has fewer fluency corrections than minimal ones, and 439 of the reported sentences have at least two. On these sentences, fluency corrections lower agreement for both groups, but only moderately (Table~\ref{tab:app-agreement}). Agreement among models drops from 0.44 to 0.39, and among annotators from 0.24 to 0.21. The gap between models and annotators remains. Fluency corrections also contain more edits than minimal ones, with 4.1 to 5.3 per sentence for the models and 3.5 for annotators.

\paragraph{Choosing one rewrite}
We score each model's rewrite, and the rewrite most similar to the others, against the human fluency references with GLEU. Single models reach 0.44 to 0.51, the selected rewrite 0.48, and the unchanged source 0.37. Choosing among rewrites by agreement thus brings no gain over the best single model, which supports keeping the rewrites as alternatives. With one fluency annotator held out, that annotator scores 0.51 against the others (439 sentences), close to the best model (0.51 on the same references). Adding the minimal references to the fluency references reorders the systems. GPT's rewrites then score below the unchanged source (0.45 against 0.47), because minimal references reward conservative changes.

\section{Additional YACLC results}
\label{app:yaclc}

This appendix gives further YACLC results and robustness checks.

\subsection{How widely edits are shared}
\label{app:spread}

\begin{figure}[t]
\centering
\begin{subfigure}{\columnwidth}
\centering
\includegraphics[width=0.85\columnwidth]{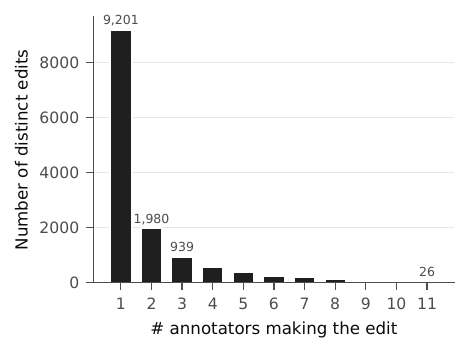}
\caption{All annotators}
\end{subfigure}
\begin{subfigure}{\columnwidth}
\centering
\includegraphics[width=0.85\columnwidth]{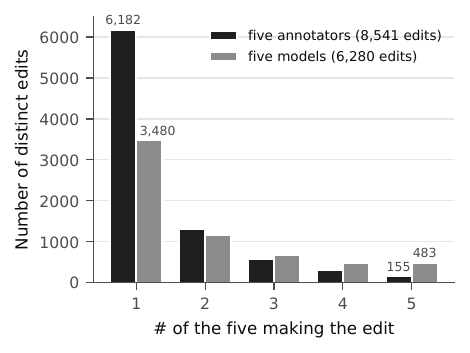}
\caption{Five annotators and five models}
\end{subfigure}
\caption{How widely each minimal edit is shared in YACLC (898 sentences, exact matches). (a) Distinct edits by the number of annotators who make them. Most sentences have 9 to 11 annotators. (b) Distinct edits by how many of five make them, for five annotators (random draws, mean of 20) and for the five models.}
\label{fig:spread}
\end{figure}

Section~\ref{sec:y-agreement} compares corrections in pairs. Figure~\ref{fig:spread} looks at the same data from the side of each edit. Panel (a) counts how many of all the annotators of a sentence make each edit, and most edits come from a single annotator. Panel (b) counts how many of five annotators, drawn at random, or of the five models make it. Annotators make more edits that only one of the five makes, and fewer edits that all five make.

\subsection{Further comparisons}
\label{app:heldout}
\label{app:repeats}
\label{app:permodel}

These comparisons add reference points and per-model details to the main results.

\paragraph{A held-out annotator} Benchmarks with several references often report how well one annotator scores against the others, as a point of comparison for systems. We hold out one annotator per sentence at random and score this annotator, and every row of Table~\ref{tab:targets}, against the remaining annotators (899 sentences, mean of 10 runs). The held-out annotator scores 0.570, within the range of single models (0.56 to 0.66), while candidate selection scores 0.703 and edit voting 0.734. This does not mean that the models correct better than people. Model corrections are central, so they often match one of many references, while an individual annotator's correction is more often an uncommon but valid choice (Section~\ref{sec:y-pools}). The annotator scores higher here than in Figure~\ref{fig:pools} (0.570 against 0.48) because it is compared with all the remaining annotators, usually eight to ten, rather than with four. On the sentences that candidate selection keeps, it scores 0.587.

\paragraph{Repeat runs} A model's corrections can vary from run to run, even with the same settings. If the gap between models and annotators reflected only this variation, a model would agree with its own second run no more than with another model. We ran every model a second time on 300 reported sentences drawn at random, for minimal corrections only and with identical settings. A model's agreement with its own second run is 0.77 (95\% CI [0.76, 0.79]), against 0.44 with another model and 0.25 between two annotators on the same sentences. It ranges from 0.64 (Qwen) to 0.92 (Mistral), and between 36\% (Qwen) and 81\% (Mistral) of the corrections are identical in both runs. A second run also adds little as a reference. A new annotator's correction scores 0.26 against one other annotator and also 0.26 against one model. A second annotator raises the score to 0.37 and a second model to 0.34, but a second run of the same model only to 0.29.

\paragraph{Per model} The main text averages over the five models. Agreement with the other models ranges from 0.43 (Mistral) to 0.47 (DeepSeek), and agreement with annotators from 0.25 (Mistral) to 0.28 (GPT). Minimal corrections contain 2.2 (DeepSeek) to 3.3 (Claude) edits per sentence, and annotators make 2.8.

\subsection{Robustness checks}
\label{app:checks}

These checks ask whether the main results depend on which models form the panel and on how corrections are split into edits. How the model answers were read is checked in Appendix~\ref{app:parsing}.

\paragraph{Leaving out one model} Rerunning the analyses with each four-model panel (for selection, the majority reference holds the edits that at least two of the other three models make) keeps every conclusion. Agreement among models ranges from 0.44 to 0.47, and among annotators stays at 0.26. Edits proposed by one model are made by about 10\% of annotators, and edits proposed by all four by 49\% to 51\%. Selection covers 77\% to 81\% of sentences with precision 0.70 to 0.75, and edit voting reaches $F_{0.5}$ 0.75 to 0.76. With three references, the most a four-model panel allows, the scores of annotator and model corrections against annotator and model references keep the same order for all five panels.

\begin{table}[t]
\centering
\small
\setlength{\tabcolsep}{4pt}
\begin{tabular}{@{}lcccc@{}}
\toprule
Edits & M--M & A--A & A--M & $\rho$ \\
\midrule
Characters, linked (main) & .449 & .256 & .269 & .535 \\
Characters, not linked & .457 & .265 & .277 & .544 \\
Words & .427 & .250 & .260 & .530 \\
Chunks & .467 & .273 & .285 & -- \\
\bottomrule
\end{tabular}
\caption{YACLC minimal corrections with other ways of splitting corrections into edits (898 sentences). M--M, A--A and A--M give the pairwise edit $F_1$ (exact) between two models, two annotators, and an annotator and a model (five annotators drawn at random, 20 draws). $\rho$ is the Spearman correlation between the number of models that propose an edit and the share of annotators who make it. It is not computed for chunks, which are formed separately for each pair of corrections.}
\label{tab:app-settings}
\end{table}

\paragraph{Edit extraction} Table~\ref{tab:app-settings} repeats the main agreement comparisons with three other ways of splitting corrections into edits. Without linking, as in the original jp-errant, each movement stays a deletion and an insertion. With words as units, the characters are segmented by Stanza's default Chinese model. Chunks follow CLEME \citep{ye-etal-2023-cleme}. The edits of two corrections that overlap or touch are merged, so that agreement no longer depends on how the changes are split, and two corrections agree on a chunk when they change it into the same text. In every setting, models agree with each other far more than annotators do, a model agrees with an annotator about as well as another annotator does, and support tracks human support. When any change to the same chunk counts, agreement rises for both groups (0.74, 0.65 and 0.64), because overlapping changes always fall into the same chunk. The gap between models and annotators narrows but remains.

Scores against references were also computed with MaxMatch \citep{dahlmeier-ng-2012-better}, which YACLC's own evaluation uses. MaxMatch splits the scored correction itself into the edits that best match a reference. Every $F_{0.5}$ is then 0.01 to 0.10 higher, and every comparison holds.

\section{WIF checks}
\label{app:wif}

\paragraph{Learner forms} The variants listed in the corpus documentation were matched exactly, case-insensitively and as whole words. An occurrence counts as corrected when an edit covering it contains the expected word.

\paragraph{LanguageTool} LanguageTool was run on each source text and each correction with its default rules and dictionaries, without the optional n-gram data. Typographic, spacing and style flags were not counted. A flag is identified by its rule and the flagged string. A source flag counts as cleared when the correction has no flag with the same rule and string. The 87\% in Section~\ref{sec:wif} is the share of source flags cleared in this way (1,468 of 1,685). The drop from 19.1 to 3.1 flags per 100 words is a different quantity, the density of all flags, with both counted per 100 words of the source. The selected targets keep 217 source flags and add 58 new ones, 275 flags in total.

\paragraph{Error types} Each agreed edit receives one type from rules tested in a fixed order, and the first rule that matches decides. The rules test in turn for punctuation (no letters or digits on either side), word order (the same words in a new order), case or accents only, a missing word, an unneeded word and word choice (a character similarity below 0.5 after removing case and accents). The remaining edits change a word into a similar form and are typed as determiner form, verb form or other word form by jp-errant's part-of-speech tags.

\section{Explanations}
\label{app:explanations}

This appendix shows an explanation generated from the records of the sentence in Table~\ref{tab:example}. The edit records, in M2 format, have one annotator block per model (0 GPT, 1 Claude, 2 Qwen, 3 DeepSeek, 4 Mistral):

\begin{scriptsize}
\begin{verbatim}
S La nurriture sa pas borta ?
A 1 2|||R|||nourriture|||REQUIRED|||-NONE-|||0
A 2 2|||M|||n'|||REQUIRED|||-NONE-|||0
A 2 3|||R|||a|||REQUIRED|||-NONE-|||0
A 4 5|||R|||disparu|||REQUIRED|||-NONE-|||0
A 1 2|||R|||nourriture|||REQUIRED|||-NONE-|||1
A 2 2|||M|||n'|||REQUIRED|||-NONE-|||1
A 2 3|||R|||a|||REQUIRED|||-NONE-|||1
A 4 5|||R|||disparu|||REQUIRED|||-NONE-|||1
A 1 2|||R|||nourriture|||REQUIRED|||-NONE-|||2
A 2 2|||M|||n'|||REQUIRED|||-NONE-|||2
A 2 3|||R|||est|||REQUIRED|||-NONE-|||2
A 4 5|||R|||partie|||REQUIRED|||-NONE-|||2
A 1 2|||R|||nourriture|||REQUIRED|||-NONE-|||3
A 2 3|||R|||, ça ne part|||REQUIRED|||-NONE-|||3
A 4 5|||U|||-NONE-|||REQUIRED|||-NONE-|||3
A 1 2|||R|||nourriture|||REQUIRED|||-NONE-|||4
A 2 2|||M|||n'|||REQUIRED|||-NONE-|||4
A 2 3|||R|||est|||REQUIRED|||-NONE-|||4
A 4 5|||R|||[?]|||REQUIRED|||-NONE-|||4
\end{verbatim}
\end{scriptsize}

The explanation was generated by Claude Sonnet 5.5 with the settings in Table~\ref{tab:models}. The prompt gave the pupil's grade and languages, the source, the five corrections, the agreed edits, the contested spots and the fluency rewrites. It asked for a short explanation of each agreed change, the options at each contested spot, and at most one optional rewrite. The full reply follows.

\begin{list}{}{\setlength{\leftmargin}{0.8em}\setlength{\rightmargin}{0pt}\setlength{\topsep}{4pt}\setlength{\partopsep}{0pt}}
\item[]\small
\textbf{\emph{nurriture} became \emph{nourriture}.} The French word for food is spelled with ``ou'' in the first part: n-o-u-r-r-i-t-u-r-e. You were very close, and the word is clear! The French sound ``ou'' is written with two letters, which is easy to mix up.

\textbf{\emph{n'} was added before \emph{sa} to make a negative sentence.} In French, a negative sentence usually has two little pieces around the verb (the action word): ``ne'' before it and ``pas'' after it. You already had ``pas'', but ``ne'' was missing. Before a vowel, ``ne'' is shortened to ``n''', so it joins the next word: ``n'a'' or ``n'est''.

\textbf{Open question, \emph{sa}.} It is not clear what you meant here. ``Sa'' sounds like ``ça'' (meaning `it/that') and also like ``a'' (from avoir, `to have') and ``est'' is written differently. There are a few options. If you meant `the food has not \ldots' (for example `has not disappeared'), you need ``n'a pas'' plus a special form of the next word. If you meant `the food is not \ldots' (for example `is not gone'), you need ``n'est pas''. Another option is ``ça ne part pas'', which means something like `it doesn't go away'. The word after it depends on this choice, so you need to decide which meaning you want first.

\textbf{Open question, \emph{borta}.} ``Borta'' is a Swedish word (it means `away/gone'), so it needs a French word. It is not clear which one you meant. ``Disparu'' means `has disappeared' and goes with ``n'a pas'' (La nourriture n'a pas disparu). ``Partie'' means `gone/left' and goes with ``n'est pas'' (La nourriture n'est pas partie). Notice that these words end differently because they go with different helper words (``a'' or ``est''), so ``sa'' and ``borta'' must be chosen together. Some of the systems could not work out a French word at all, so the choice is yours: think about what you wanted to say about the food.

\textbf{Optional.} If you want your sentence to sound a bit more natural in everyday French, you could say ``La nourriture n'est plus là ?'', which means `The food is not there anymore?'. This is only an option, and your idea was not wrong because of it.
\end{list}

The explanation uses the records well. It presents the agreed edits as settled changes and turns the contested spots into a question for the pupil, instead of picking one answer. It identifies \emph{borta} as Swedish, states that the two contested words must be chosen together, and keeps the fluency rewrite optional. It also contains two linguistic errors. It says that \emph{sa} sounds like \emph{a}, when it sounds like \emph{ça}. It also attributes the different endings of \emph{disparu} and \emph{partie} to the auxiliaries, when the extra \emph{-e} of \emph{partie} comes from agreement with the feminine noun \emph{nourriture}, which happens with \emph{être} but not with \emph{avoir}. A fluent explanation that is closely tied to the records can thus still be partly wrong.

\section{Declaration of AI assistance in research and writing}

During the preparation of this work, the authors used OpenAI ChatGPT and Anthropic Claude to assist with language editing, sentence restructuring, manuscript organization, and improving the clarity and consistency of the technical and mathematical exposition, as well as with organizing and cleaning the analysis code and repository documentation. The authors reviewed and edited all AI-assisted content, verified the formal arguments and implementations, and take full responsibility for the content of the article.

\end{document}